\pdfoutput=1
\documentclass{article}

\usepackage{arxiv}
\usepackage[utf8]{inputenc}
\usepackage[T1]{fontenc}
\usepackage{microtype}
\usepackage{graphicx}
\usepackage{booktabs}
\usepackage{xcolor}
\usepackage{colortbl}
\usepackage{amsmath}
\usepackage{amssymb}
\usepackage{mathtools}
\usepackage{xspace}
\usepackage[round]{natbib}

\usepackage{caption}
\usepackage{algorithm}
\usepackage{algpseudocode}
\usepackage{multirow}
\usepackage{array}
\newcommand{\Rea}{\mathcal{R}}
\newcommand{\Per}{\mathcal{P}}
\newcommand{\method}{AoA\xspace}
\newcommand{\Sstrict}{\textsf{strict}}
\newcommand{\Stype}{\textsf{type}}
\newcommand{\Sboth}{\textsf{both}}
\newcommand{\Sdrp}{\textsf{drp}}
\newcommand{\ans}{\textsc{Answer}}
\newcommand{\ask}{\textsc{Ask}}

\newcommand{\DiagItems}{4{,}566}
\newcommand{\DiagPhiCross}{0.72}
\newcommand{\DiagPhiSame}{0.85}
\newcommand{\LendrpStrict}{158}
\newcommand{\LendrpType}{116}
\newcommand{\LenseStrict}{122}
\newcommand{\LenseType}{205}

\usepackage[colorlinks=true,linkcolor=blue!50!black,citecolor=blue!50!black,urlcolor=blue!50!black]{hyperref}
\usepackage[capitalize,noabbrev]{cleveref}

\makeatletter\renewenvironment{table}{\@float{table}}{\end@float}\makeatother

\definecolor{linkblue}{rgb}{0.21,0.49,0.74}
\newcommand{\AoASplit}{AoA\xspace}\newcommand{\AoASwitch}{AoA-Switch\xspace}\newcommand{\AoABoth}{AoA-Both\xspace}

\makeatletter
\DeclareRobustCommand\onedot{\futurelet\@let@token\@onedot}
\def\@onedot{\ifx\@let@token.\else.\null\fi\xspace}
\def\eg{\emph{e.g}\onedot}

\makeatother

\renewcommand{\cite}{\citep}

\title{When Is Information Seeking Enough?\\ An Agreement-Based Stopping Rule for Text-Only Agentic LLMs on Visual Questions}
\renewcommand{\shorttitle}{When Is Information Seeking Enough?}
\author{Hanling Jiang \qquad Rui Chu \qquad Yingjie Lao \qquad Shuchin Aeron\\  Tufts University\\ \texttt{\{Hanling.Jiang, Rui.Chu, Yingjie.Lao, Shuchin.Aeron\}@tufts.edu}}
\date{}

\begin{document}
\maketitle

\begin{abstract}
Decoupled frameworks let a text-only reasoning large language model (LLM) acquire visual evidence from a vision--language model (VLM) and, in multi-round agentic frameworks, decide at each round whether to query the VLM again or to answer.
Most such frameworks base this decision on the LLM's self-assessment, although the LLM cannot inspect the image to verify the VLM's outputs or identify what they omit.
We propose Agree-or-Ask (\method), a training-free framework that adds an agreement check to this self-assessment and conditions two samples of the LLM on different question-agnostic descriptions of the image: the loop stops once the two samples agree on the answer, and otherwise turns their requests or disagreement into questions for the VLM.
In the same loop, two samples that stop on agreement are \textbf{1.6 to 2.0 points} more accurate than a single sample with a self-judged stop, and a second description adds \textbf{0.7 to 1.0 points}.
With different descriptions, a first-round agreement is also more often correct than with a shared or concatenated description.
\method{} exceeds the published results of decoupled frameworks in \textbf{all 17} comparisons across 4 VLM--LLM pairs and 5 benchmarks, by \textbf{4.4 points} on average.
Our results suggest that text-only LLMs could answer visual questions more accurately than prior decoupled frameworks have shown.
Code is available at \url{https://github.com/HanlingJ/agree-or-ask}.
\end{abstract}

\section{Introduction}
\label{sec:intro}

\begin{figure*}[t]
\centering
\includegraphics[width=\textwidth]{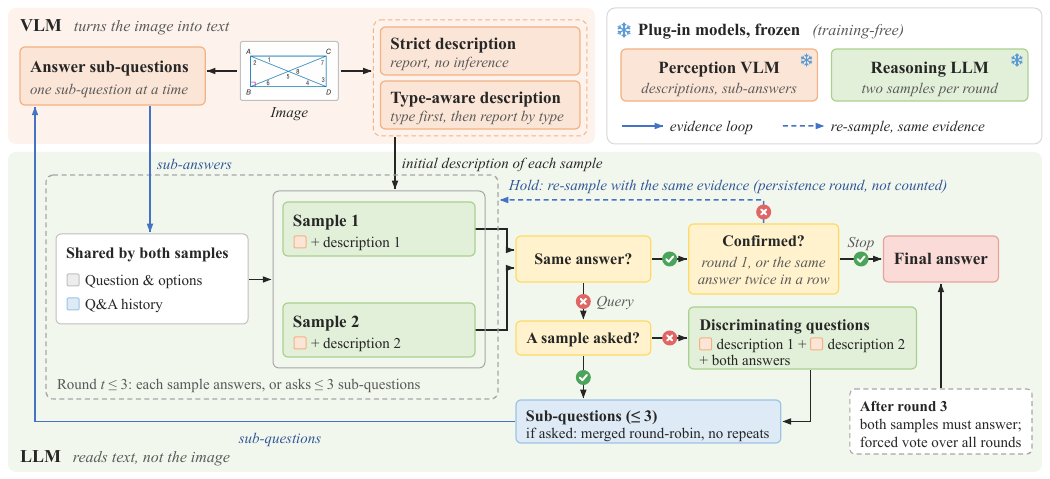}
\caption{Overview of \method. Before round~1, the VLM produces two question-agnostic descriptions; sample~1 of the text-only LLM is conditioned on description~1 and sample~2 on description~2, and both samples share the history of sub-questions and answers. At each round, each sample either answers or poses up to three sub-questions. An agreement reached from the descriptions alone terminates the loop; an agreement after the first round must recur in a persistence round, a redraw from the same evidence that issues no query and does not count toward the three rounds. Otherwise, the sub-questions of the querying samples are merged round-robin without duplicates and sent to the VLM; if no sample poses a sub-question, the Questioner generates discriminating questions from both descriptions and the answers given. If no agreement is reached within three rounds, a forced vote over the answers determines the prediction.}
\label{fig:flow}
\end{figure*}

Reasoning large language models (LLMs) such as OpenAI o1~\cite{openai2024reason,openai2024o1}, DeepSeek-R1~\cite{guo2025deepseekr1} and Qwen3~\cite{yang2025qwen3} achieve high accuracy on competition mathematics and expert-level science problems by generating long chains of thought~\cite{wei2022cot}.
Vision--language models (VLMs) have adopted the same paradigm through structured step-by-step reasoning~\cite{xu2025llavacot} and R1-style reinforcement learning~\cite{yang2025r1onevision,shen2025vlmr1}.

Long reasoning chains nevertheless remain challenging for VLMs: as a chain lengthens, the model increasingly conditions on its own generated text and loses grounding in the image~\cite{jia2025drp}.
Moreover, the language backbones of VLMs lag behind state-of-the-art reasoners, and upgrading them requires costly vision--language realignment~\cite{gou2026rapid}.
Decoupled frameworks address both issues by separating perception from reasoning: a text-only reasoning LLM performs the reasoning and queries a VLM, which perceives the image, for the visual evidence it requires~\cite{you2023idealgpt,jia2025drp,zhang2025seeingeye,zhou2024proreason,li2025vista}.
DRP~\cite{jia2025drp}, for instance, first requests a general description and then, as described in its paper, poses follow-up questions until the LLM deems the evidence sufficient.
Such frameworks allow the LLM to be replaced by a stronger one without retraining the VLM~\cite{gou2026rapid}.

Without access to the image, the LLM relies on the descriptions it receives and on the answers to its queries. This reliance casts visual question answering as \emph{sequential visual information seeking}: at each round, the LLM must determine what to query and whether the evidence gathered so far suffices.
Most existing frameworks leave the decision to stop to the agent itself: the LLM declares the evidence sufficient~\cite{you2023idealgpt,jia2025drp,zhang2025seeingeye,zhang2026csmr,wang2024videoagent}, or a referee agent assesses its sufficiency~\cite{zhou2024proreason}. Other frameworks terminate when the answer repeats across rounds~\cite{chen2023ipvr} or when a fixed budget of rounds or questions is exhausted~\cite{zhu2023chatcaptioner}.

\begin{figure*}[t]
\centering
\includegraphics[width=\textwidth]{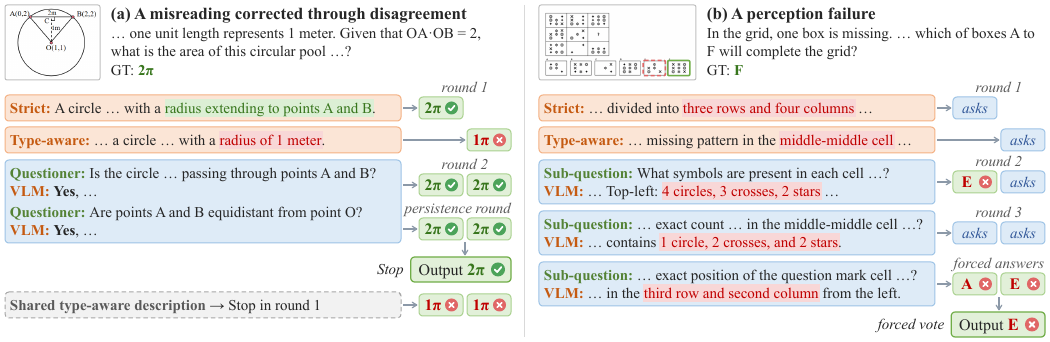}
\caption{Two trajectories of \method{} with 7B + 32B (excerpts). Each row shows the evidence available to the samples and their answers (left: sample~1, right: sample~2). (a)~The type-aware description mistakes the 1\,m segment for the radius; after three discriminating questions (two shown), both samples answer $2\pi$ in round~2 and in the persistence round, whereas with a shared type-aware description (grey), the loop terminates on $1\pi$ in round~1. (b)~The VLM mislocates the missing cell and miscounts the symbols (one of three sub-questions per round shown); the samples fail to agree, and the forced vote is incorrect.}
\label{fig:qual}
\end{figure*}

Such self-assessment is limited in two respects.
First, the agent cannot verify the VLM's outputs or identify what they omit: a description may misread a label, a value or the shaded region of a plot, and the LLM then treats the error as an observation and may commit to a confident but incorrect answer (\cref{fig:qual}a). A description may also omit the detail on which the question hinges, and the LLM, unaware of the omission, may substitute an assumption for it.
Follow-up questions can correct some of these errors~\cite{jia2025drp}, but the LLM cannot query details that it does not know to be missing, and re-querying the same VLM can reproduce the same misreading.
Second, the agent may misjudge when to stop: premature termination yields answers based on incomplete evidence, whereas excessive querying adds latency, token overhead and noise, and can overturn a correct answer.
Consequently, the accuracy of a decoupled framework is bounded by the visual evidence that its LLM acquires, and the accuracies reported for existing frameworks may underestimate the visual reasoning capability of their LLMs.

We instead ground the decision to answer in the agreement between independent samples of the LLM, and the choice of what to query in their disagreement.
Agreement between independent samples is a common proxy for confidence in an answer: self-consistency uses it to select an answer~\cite{wang2023selfconsistency}, and its early-stopping variants use it to decide when to stop sampling~\cite{li2024esc,aggarwal2023adaptive}.
Conversely, a disagreement can indicate what remains ambiguous about the image and can be converted into a query to the VLM.
The reliability of both signals depends on the evidence on which the samples are conditioned: a single description can mislead or omit information, and samples that share it can agree on its error.
However, most existing multi-round frameworks condition the LLM on a single description, and the methods that read several descriptions aggregate their answers within a single round~\cite{qu2024mvp,byun2025tts}, without using the agreement between samples to decide when to stop and what to query.

Agree-or-Ask (\method) builds on a DRP-style loop with three modifications (\cref{fig:flow}). First, the VLM produces two different question-agnostic descriptions of the image: a \emph{strict} description, which transcribes the visible content, and a \emph{type-aware} description, which follows the structure of the image type; both prompts instruct the VLM to report only what is shown, without solving or calculating. Second, two samples of the LLM, each conditioned on one of these descriptions (giving each sample both is about as accurate; \cref{sec:abl_desc}), answer or query the VLM at each round, and the loop terminates when their answers agree. An agreement reached after sub-answers must recur under resampling, and if no agreement is reached within three rounds, a vote over the answers, the \emph{forced vote}, determines the prediction. Third, a disagreement is converted into queries to the VLM, posed by the querying samples or, when no sample poses a question, by a separate LLM call, the \emph{Questioner}, conditioned on both descriptions and the answers given (\cref{fig:qual}a).

\noindent Our contributions are as follows:
\begin{itemize}
\item We propose \method, a training-free framework that requires no external tools or expert models, in which the decision to stop is gated by the agreement between two LLM samples conditioned on different question-agnostic descriptions of the image. With the same VLM and LLM, it exceeds the published results of decoupled frameworks in \textbf{all 17} comparisons, by \textbf{4.4 points} on average (\cref{sec:method,sec:main}).
\item We show that inter-sample agreement is a more reliable stopping signal than self-assessment: with the same descriptions and round budget, two samples that stop on agreement are \textbf{1.6 to 2.0 points} more accurate than a single self-judged sample (\cref{sec:abl_ladder}).
\item We further show that a second description raises accuracy: it adds \textbf{0.7 to 1.0 points} in \method{}, about as much when the two descriptions are assigned to the samples in two other ways, and \textbf{1.3 points} for a single self-judged sample (\cref{sec:abl_desc}).
\end{itemize}

\section{Related Work}
\label{sec:related}

\paragraph{Single-pass captioning and iterative agentic frameworks.}
Caption-then-reason pipelines convert the image into text once and delegate the reasoning to a language model~\cite{yang2022pica,zeng2023socratic,tiong2022pnpvqa,guo2023img2prompt,hu2023promptcap,qiao2024prism}.
Recent work optimizes the captioner for a downstream reasoner, either with supervised data~\cite{lu2025omnicaptioner} or with rewards computed by a frozen LLM~\cite{gou2026rapid,xing2026caprl,gkountouras2026acrl}.
Such single-pass pipelines involve no stopping decision.
Multi-round frameworks allow the LLM to query a VLM for additional information~\cite{you2023idealgpt,zhu2023chatcaptioner,chen2023ipvr,jia2025drp,zhang2025seeingeye,zhou2024proreason,li2025vista,zhang2026csmr} or to refine the description iteratively~\cite{li2024cvrllm}.
In DRP~\cite{jia2025drp}, an LLM Reasoner requests a general description from a VLM Observer and poses up to three follow-up questions per round, answering once its own sufficiency check is satisfied. Our framework retains this loop but modifies the initial context of the samples, the stopping criterion and the queries issued upon disagreement.
These frameworks differ in their stopping criteria (\cref{sec:intro}), and most provide the LLM with a fixed initial context, typically a single description.

\paragraph{Agreement-based stopping.}
Agreement among sampled answers is a common proxy for confidence~\cite{wang2023selfconsistency,manakul2023selfcheckgpt}, and semantic entropy estimates uncertainty over clusters of semantically equivalent answers~\cite{kuhn2023semantic,farquhar2024semantic}.
Early-stopping variants of self-consistency terminate sampling once a window of samples agrees~\cite{li2024esc} or once a criterion on the answer counts indicates confidence in the majority answer~\cite{aggarwal2023adaptive}.
MiCP~\cite{zhou2026micp} calibrates per-turn stopping thresholds on the agreement among answers resampled from the same context, with conformal coverage guarantees, in multi-turn RAG and ReAct pipelines.
DIV-SE~\cite{naik2023divse}, DiVeRSe~\cite{li2023diverse} and Medprompt~\cite{nori2023medprompt} diversify prompts or reasoning formats, and sampling can terminate early once two samples in different reasoning formats agree~\cite{saparkhan2026cotpot}.
In these methods, the samples condition on the same evidence, and diversity is introduced through the model, the prompt or the reasoning format.
Other work learns when to stop: in referential visual dialogue~\cite{devries2017guesswhat}, a learned decision component chooses between asking a follow-up question and guessing~\cite{shekhar2018asknomore}, and selective VQA learns when to abstain from answering~\cite{whitehead2022reliable}.
Unlike these learned components and the calibrated thresholds of MiCP, our stopping rule is training-free and requires no calibration data or external expert models.

\paragraph{Multiple descriptions and diverse evidence.}
Several methods employ multiple descriptions of the same image.
PNP-VQA~\cite{tiong2022pnpvqa} and Img2Prompt~\cite{guo2023img2prompt} feed several question-guided captions jointly to a single reader, a fusion-in-decoder QA model and a frozen LLM, respectively.
MVP~\cite{qu2024mvp} prompts a VLM to answer from the image together with each of several descriptions generated under different prompts, and aggregates the answers by a certainty-weighted vote.
\citet{byun2025tts} condition separate LLM calls on different sampled descriptions and aggregate their answers by voting.
These methods aggregate the descriptions or their answers within a single round.
They also differ from our setting: MVP targets hallucination, and its answering model is the VLM, which observes the image and uses the descriptions as additional context; \citet{byun2025tts} address medical diagnosis.
Samples may also be conditioned on different evidence: different retrieved documents~\cite{shi2024replug,soudani2026r2c}; the outputs of different retrieval tools, with a debate that terminates early upon agreement~\cite{jeong2026toolmad}; a shared evidence pool plus a disjoint private subset per agent~\cite{li2026infodelphi}; or different frame subsets of a long video, with the answer returned directly when the subsets agree~\cite{suo2025trial}.
In these works, the answering model accesses the evidence directly. In our setting, the evidence consists of descriptions of the same image for a reasoner that cannot observe it, and a disagreement additionally triggers the next query to the VLM.
LVAgent~\cite{chen2025lvagent} likewise stops once more than half of its agents give the same answer, and otherwise has each agent draw on all agents' answers to regenerate the key information for the next retrieval; DART~\cite{sivakumaran2026dart} has an LLM recruit expert tools when VLM agents disagree. In both, the agents are different VLMs that observe the visual input.
To our knowledge, no prior decoupled framework stops when samples that read different descriptions agree, and turns their disagreement into questions for the VLM.

\section{Method}
\label{sec:method}

\subsection{Problem formulation}
\label{sec:setting}

An item $x=(I,q,O)$ consists of one or more images $I$, a question $q$ and, for multiple-choice items, the options $O$.
We follow the decoupled setting of DRP~\cite{jia2025drp} and IdealGPT~\cite{you2023idealgpt} (\cref{fig:flow}).
A frozen VLM, the \emph{Perception Module} $\Per$, maps $I$ and a text request $r$ to a text output $\Per(I,r)$; $q$, $O$ and candidate answers are excluded from its prompt templates.
A frozen text-only LLM, the \emph{Reasoning Module} $\Rea$, reasons about $q$ without access to $I$.

\paragraph{Samples and context.}
The Reasoning Module $\Rea$ draws $K$ decision samples.
Before round~1, sample $j\in[K]$ receives an initial description generated by $\Per$ with the prompt $r_{\pi(j)}$ of its description type $\pi(j)$:
\begin{equation}
c^{(j)}=\Per\big(I,r_{\pi(j)}\big).
\label{eq:context}
\end{equation}
The samples also share a history $H_t$ of sub-questions and their answers, empty before round~1 ($H_1=\emptyset$).
In round $t$, sample $j$ conditions on its evidence $E_t^{(j)}=(c^{(j)},H_t)$ and either answers or poses at most $m$ sub-questions:
\begin{equation}
\begin{split}
d_t^{(j)}&\sim\Rea\big(\cdot\mid q,O,E_t^{(j)}\big),\\
d_t^{(j)}&\in\{\ans(y)\}\cup\{\ask(S):|S|\le m\}.
\end{split}
\label{eq:decision}
\end{equation}
The Perception Module $\Per$ answers each sub-question in the set $S_t$ sent in round $t$ from $I$ and the sub-question alone, using the sub-question prompt of DRP (a JSON reply with a rationale and an answer), and the answers are appended to the history:
\begin{equation}
H_{t+1}=H_t\cup\big\{\big(s,\Per(I,s)\big):s\in S_t\big\}.
\label{eq:history}
\end{equation}
At most $n$ rounds query $\Per$.

\paragraph{Agreement.}
Let $\kappa$ map an answer to a normalized key (option letter or set of letters, number by value or normalized string; \cref{sec:supp_impl}), $\mathcal{J}_t$ be the set of samples that answer in round $t$, and $\mathcal{Y}_t$ their answers.
The samples agree when each of them answers and their answers share a single key:
\begin{equation}
A_t=\mathbf{1}\big[\,\mathcal{J}_t=[K]\ \wedge\ |\kappa(\mathcal{Y}_t)|=1\,\big].
\label{eq:agree}
\end{equation}
As described in its paper, DRP draws a single sample and stops as soon as it answers; we term this rule a \emph{self-judged stop}.
Agreement-based rules stop when $A_t=1$, as ESC~\cite{li2024esc}, an early-stopping variant of self-consistency~\cite{wang2023selfconsistency}, does once a window of samples agrees.
Most existing frameworks condition the reasoner on a single description, $c^{(j)}=c$. \Cref{sec:ablation} compares both rules within the same loop, with one or two descriptions.

\subsection{Agree-or-Ask}
\label{sec:aoa}

\method modifies three components of this loop: the descriptions on which the samples are conditioned, the stopping rule and the queries issued upon disagreement.

\paragraph{Two descriptions.}
The two samples are conditioned on two different descriptions of the image (prompts in \cref{sec:supp_prompts}).
The \emph{strict} description, \Sstrict{}, is a detailed account of the visible content, for which the prompt requests verbatim transcription of text and numbers and excludes solving and inference.
For the \emph{type-aware} description, \Stype{}, the prompt requests the image type followed by the corresponding structure, such as the axes, legend and data values of a chart or the labels and marks of a diagram.
Neither prompt contains $q$, and both instruct $\Per$ to report only what is shown, without solving or calculating, so that an erroneous inference is less likely to reach $\Rea$ as an observation.
With $K=2$, sample~1 reads \Sstrict{} and sample~2 reads \Stype{} in every draw ($\pi(1)=\Sstrict$, $\pi(2)=\Stype$). \Cref{sec:abl_desc} compares two other assignments of the descriptions to the samples: \AoABoth{}, in which both samples read the concatenation of the two descriptions, \Sboth{}, in every draw, and \AoASwitch{}, which assigns the descriptions as \method{} in round~1 and as \AoABoth{} in all later draws, including persistence rounds and forced answers.
The history remains shared. The evidence of the two samples therefore differs only in the initial description, so that a conflict between the two descriptions can surface as a disagreement between the samples, which is then converted into a query to the VLM (\cref{fig:qual}a).

\begin{algorithm}[t]
\caption{Agree-or-Ask (\method)}
\label{alg:aoa}
\footnotesize
\begin{algorithmic}[1]
\Require item $(I,q,O)$; modules $\Per$, $\Rea$; description types $\pi(1),\dots,\pi(K)$; budget $(n,m)$
\State $c^{(j)} \gets \Per(I, r_{\pi(j)})$ for $j\in[K]$ \Comment{descriptions}
\State $H \gets \emptyset$; \ $\mathcal{L} \gets [\,]$ \Comment{shared history; answers given}
\State $p \gets \bot$; \ $t \gets 1$; \ $D \gets 0$ \Comment{pending key; round; draws}
\While{$t \le n$ \textbf{and} $D < 3n+1$}
  \State $D \gets D+1$; draw the decisions $d^{(j)} \sim \Rea(\cdot\mid q, O, c^{(j)}, H)$, $j\in[K]$ \Comment{each answers or asks}
  \State append the answers among the $d^{(j)}$ to $\mathcal{L}$
  \If{all samples answer, with a single key $k$}
    \If{$H=\emptyset$ \textbf{or} $k=p$}
      \State \Return the agreed answer \Comment{\textsc{Stop}}
    \EndIf
    \State $p \gets k$ \Comment{\textsc{Hold}: persistence round}
  \Else
    \State $p \gets \bot$; \ $S \gets Q_t$ \Comment{\textsc{Query}}
    \If{$S=\emptyset$ \textbf{and} some sample answered}
      \State $S \gets \textsc{Disc}_m$ \Comment{Questioner}
    \EndIf
    \State $H \gets H \cup \{(s,\Per(I,s)) : s\in S\}$; \ $t \gets t+1$ \Comment{sub-answers}
  \EndIf
\EndWhile
\State append the forced answers $y_{\mathrm{f}}^{(j)} \sim \Rea_{\mathrm{f}}(\cdot\mid q, O, c^{(j)}, H)$, $j\in[K]$, to $\mathcal{L}$
\State \Return the first answer in $\mathcal{L}$ whose key is the most frequent \Comment{forced vote}
\end{algorithmic}
\end{algorithm}

\paragraph{Gate.}
The gate keeps a pending key $p$, the key of an agreement that awaits confirmation, initially $\bot$.
After each draw of the $K$ decisions, it takes one of three actions:
\begin{equation}
\begin{cases}
\textsc{Stop} & \text{if } A_t{=}1\wedge\big(H_t{=}\emptyset\vee\kappa(y_t){=}p\big),\\
\textsc{Hold} & \text{if } A_t{=}1\wedge H_t{\neq}\emptyset\wedge\kappa(y_t){\neq}p,\\
\textsc{Query} & \text{if } A_t{=}0,
\end{cases}
\label{eq:gate}
\end{equation}
where $y_t$ is the agreed answer.
\textsc{Stop} returns $y_t$.
An agreement before any sub-answer terminates the loop immediately.
Once sub-answers have been added, the samples condition on the same sub-answers, and an agreement may then arise by chance even when the evidence is insufficient. \textsc{Hold} therefore requires the agreement to recur under resampling: it sets $p\gets\kappa(y_t)$ and redraws both samples with new seeds from the same evidence (a \emph{persistence round}; \cref{fig:qual}a).
If the new draw agrees on $p$, the loop terminates; if it agrees on a different key, that key becomes pending; otherwise, the gate issues a query.
A persistence round issues no query to $\Per$ and does not count toward the $n$ rounds.
\textsc{Query} sets $p\gets\bot$ and sends sub-questions to $\Per$, as described next.

\paragraph{From disagreement to sub-questions.}
A disagreement takes one of two forms, each of which determines the sub-questions of the round.
With $Q_t=\textsc{Merge}_m\big(\{S_t^{(j)}\}_{j\notin\mathcal{J}_t}\big)$ denoting the merged sub-questions of the querying samples,
\begin{equation}
S_t=\begin{cases}
Q_t & \text{if } Q_t\neq\emptyset,\\
\textsc{Disc}_m\big(c^{(1)},c^{(2)},H_t,q,O,\mathcal{Y}_t\big) & \text{if } Q_t=\emptyset \text{ and } \mathcal{J}_t\neq\emptyset,\\
\emptyset & \text{otherwise}.
\end{cases}
\label{eq:query}
\end{equation}
\emph{At least one sample poses sub-questions.}
The sub-questions $S_t^{(j)}$ of the querying samples are merged into a single list.
The operator $\textsc{Merge}_m$ interleaves them round-robin (the first sub-question of each querying sample, then the second, and so on), discards any sub-question that duplicates one already selected in this round (ignoring case), and stops after $m$ sub-questions.
If one sample answers while the other queries, the sub-questions of the latter are sent and the answer is retained for the forced vote.
Both samples then condition on the sub-answers in the shared history; the evidence requested by one sample thereby also reaches the other.
\emph{No sample poses a sub-question, but at least one answers,} as when both samples answer but disagree.
A separate call to $\Rea$, the \emph{Questioner}, then generates the sub-questions: $\textsc{Disc}_m$ conditions on both descriptions, the history, $q$, $O$ and the distinct candidate answers $\mathcal{Y}_t$, and poses up to $m$ questions about the image whose answers would discriminate between the candidates.
Each sample remains conditioned on its own description and receives, through $H_t$, the answers of $\Per$ to the questions that the Questioner derives from both descriptions.
In both cases, a disagreement is converted into a question about the image.

\paragraph{Termination and cost.}
If $n$ rounds have ended in \textsc{Query} without termination, or the loop reaches its cap of draws, each sample produces a forced answer ($\Rea_{\mathrm{f}}$ in \cref{alg:aoa}) from the same evidence, with a prompt that requests its best answer and removes the option to query. A \textsc{Query} that yields no sub-question issues no call to $\Per$ but still counts toward the $n$ rounds.
Let $\mathcal{L}$ be the ordered list of the answers given during the loop, including the answer of a sample whose partner queried, followed by the $K$ forced answers.
The loop returns the first answer in $\mathcal{L}$ whose key is the most frequent one, $\hat k$ (the \emph{forced vote}):
\begin{equation}
\hat k=\operatorname*{arg\,max}_{k}\ \sum_{y\in\mathcal{L}}\mathbf{1}\big[\kappa(y)=k\big].
\label{eq:vote}
\end{equation}
A loop with $D$ draws, $N_{\textsc{d}}$ discriminating calls, $F\in\{0,1\}$ forced answers per sample and $K_{\mathrm{c}}$ descriptions issues
\begin{equation}
C_{\Rea}=K\,(D+F)+N_{\textsc{d}},\qquad C_{\Per}=K_{\mathrm{c}}+|H|
\label{eq:cost}
\end{equation}
calls to $\Rea$ and $\Per$, where $|H|$ is the number of sub-answers.
We use $K=2$, $n=3$ and $m=3$ in every setting, cap the loop at $3n+1$ draws including persistence rounds, and summarize the loop in \cref{alg:aoa}.
The two samples share the per-round budget of $m=3$ sub-questions, as in DRP~\cite{jia2025drp}.

\section{Experiments}
\label{sec:exp}
\suppressfloats[t]

\begin{table*}[t]
\centering
\small
\setlength{\tabcolsep}{6pt}
\resizebox{\ifdim\width>\linewidth\linewidth\else\width\fi}{!}{\begin{tabular}{@{}llccccc@{}}
\toprule
VLM + LLM & Method & MathVista & MathVision & MMMU & WeMath & LogicVista \\
\midrule
\multirow{3}{*}{\shortstack[l]{Qwen2.5-VL-3B\\+ Qwen3-8B}} & RAPID (training-free)\textsuperscript{a}~\cite{gou2026rapid} & 65.5 & 39.1 & 59.0 & 31.1 & 48.3 \\
 & SeeingEye\textsuperscript{a,b}~\cite{zhang2025seeingeye} & -- & -- & 60.8 & -- & -- \\
 & \method & \textbf{69.7} & \textbf{46.3} & \textbf{64.0} & \textbf{33.1} & \textbf{54.1} \\
\midrule
\multirow{2}{*}{\shortstack[l]{RACRO-7B-CRO\\+ Qwen3-8B}} & RACRO\textsuperscript{a}~\cite{gou2025racro} & 70.0 & 41.5 & 60.6 & 38.6 & 50.1 \\
 & \method & \textbf{73.9} & \textbf{48.8} & \textbf{65.7} & \textbf{38.8} & \textbf{56.6} \\
\midrule
\multirow{2}{*}{\shortstack[l]{Qwen2.5-VL-7B\\+ Qwen3-4B}} & DRP~\cite{jia2025drp} & -- & 43.2 & -- & 34.7 & 50.8 \\
 & \method & 72.3 & \textbf{46.5} & 62.3 & \textbf{39.6} & \textbf{55.5} \\
\midrule
\multirow{2}{*}{\shortstack[l]{Qwen2.5-VL-7B\\+ Qwen3-32B}} & DRP~\cite{jia2025drp} & -- & 46.6 & -- & 40.2 & 56.6 \\
 & \method & 75.0 & \textbf{53.9} & 69.7 & \textbf{43.6} & \textbf{57.0} \\
\bottomrule
\end{tabular}
}
\caption{Accuracy (\%) of \method{} and of published decoupled frameworks with the same VLM and LLM (results from the respective papers; --: not reported); scoring of \method{}: \cref{sec:setup}. WeMath: Score (Strict). Bold: the better result of each comparison. \textsuperscript{a}The VLM receives the question; in RAPID and RACRO, it also writes a tentative solution for the LLM, and in the released code of SeeingEye, it also receives the options in each round. \textsuperscript{b}The released code also passes the image to GPT-4o-mini, a third model; the paper does not state whether its result uses it.}
\label{tab:main}
\end{table*}

\subsection{Setup}
\label{sec:setup}

\paragraph{Settings and baselines.}
We evaluate four pairs of a VLM and an LLM, hereafter \emph{settings}, each used by a published decoupled framework: 3B + 8B, Qwen2.5-VL-3B-Instruct~\cite{bai2025qwen25vl} with Qwen3-8B~\cite{yang2025qwen3}, as in RAPID (training-free)~\cite{gou2026rapid} and SeeingEye~\cite{zhang2025seeingeye}, which reports results on MMMU; RACRO + 8B, the released captioner RACRO-7B-CRO of RACRO~\cite{gou2025racro}, the first version of RAPID~\cite{gou2026rapid}, with Qwen3-8B; and 7B + 4B and 7B + 32B, Qwen2.5-VL-7B-Instruct with Qwen3-4B or Qwen3-32B, as in DRP~\cite{jia2025drp}.
Baseline results are taken from the respective papers, and comparisons are restricted to settings with the same two models (\cref{tab:main}).

\paragraph{Benchmarks and evaluation.}
We use the full official sets of MathVista testmini~\cite{lu2024mathvista} (1,000 questions), MathVision test~\cite{wang2024mathvision} (3,040), MMMU val~\cite{yue2024mmmu} (900), WeMath testmini~\cite{qiao2025wemath} (1,740 questions from 525 problems) and LogicVista~\cite{xiao2024logicvista} (447, as in VLMEvalKit).
We score every run on the full visible reply, the text after the thinking trace, with the unmodified VLMEvalKit~\cite{duan2024vlmevalkit} and GPT-4o-mini as the judge, as the released code of RAPID and DRP does; our evaluation thus follows RAPID, RACRO and DRP (SeeingEye released no scoring code). \Cref{sec:supp_parsed} also gives the score of the final answer parsed from the loop.
Differences between our runs are paired over questions, with 95\% confidence intervals from a bootstrap that resamples the questions 4,000 times, per benchmark (WeMath: over its 525 problems) or over all questions of several benchmarks and settings, with questions weighted equally (WeMath per question).

\paragraph{Implementation.}
The Reasoning Module $\Rea$ runs Qwen3 in thinking mode (temperature 0.6, top-$p$ 0.95, top-$k$ 20, a cap of 12,288 tokens on thinking and answer together; \cref{sec:supp_impl}), and $\Per$ decodes greedily with up to 1,024 tokens.
The published results with Qwen3 also use its thinking mode: DRP states this, and the released code of RAPID, RACRO and SeeingEye keeps the Qwen3 default, which enables thinking mode.

\subsection{Main results}
\label{sec:main}

\method{} exceeds the published results in all 17 comparisons of \cref{tab:main}, by 4.4 points on average. The margins are largest on MathVision (+3.3 to +7.3 points) and smallest on WeMath with RACRO + 8B (+0.2) and on LogicVista with 7B + 32B (+0.4). Against DRP, they are smaller with Qwen3-32B than with Qwen3-4B on WeMath (+3.4 versus +4.9) and LogicVista (+0.4 versus +4.7) and larger on MathVision (+7.3 versus +3.3).
The baselines also differ from \method{} in how they acquire visual evidence. RAPID and RACRO describe the image once, with the question given to the VLM, which also writes a tentative solution for the reasoner (in RACRO, the VLM is a captioner trained for the reasoner), whereas the descriptions of \method{} are question-agnostic. DRP and SeeingEye query the VLM over multiple rounds and, as described in their papers, stop when the reasoner judges the evidence sufficient. With DRP's VLM prompts, our loop remains above DRP's published results in five of the six comparisons (\cref{sec:supp_assign}).

\subsection{Inference cost}
\label{sec:cost}

Per question (\cref{eq:cost}), \method{} issues 5.55 reasoner and 5.56 VLM calls on average over the four settings, including the discriminating and forced-answer calls and the two descriptions, and its reasoner generates 12.2k--15.2k tokens per question (mean over the benchmarks of a setting) in thinking mode.

\section{Ablation study}
\label{sec:ablation}

\begin{table}[t]
\centering
\small
\setlength{\tabcolsep}{3pt}
\resizebox{\ifdim\width>\linewidth\linewidth\else\width\fi}{!}{\begin{tabular}{@{}lcccccccc@{}}
\toprule
 & $n$ & Pers. & $\Delta$ & $\uparrow/{=}/\downarrow$ & Sig.\,$\downarrow$ & Pub. & $\Rea$ calls & $\Per$ calls \\
\midrule
\method & 3 & \checkmark & -- & -- & -- & 17/17 & 5.55 & 5.56 \\
 & 3 & & $-$0.23 & 3/4/13 & 4 & 16/17 & 4.56 & 5.25 \\
 & 2 & \checkmark & $-$0.08 & 8/3/9 & 1 & 16/17 & 4.56 & 4.69 \\
 & 2 & & $-$0.20 & 9/1/10 & 1 & 16/17 & 4.00 & 4.56 \\
\bottomrule
\end{tabular}
}
\caption{Persistence round (Pers.) and round budget $n$ of \method{} (20 runs: the five benchmarks of each of the four settings; scoring of \cref{tab:main}). $\Delta$: change in accuracy (points), averaged over the 20 runs; $\uparrow/{=}/\downarrow$: runs above, equal to, below \AoASplit; Sig.\,$\downarrow$: paired 95\% interval below zero; Pub.: comparisons of these runs in \cref{tab:main} above the published result. Calls per question, averaged over the 20 runs. Per run: \cref{sec:supp_gate}.}
\label{tab:gate}
\end{table}

\newsavebox{\TabThreeObj}\newsavebox{\FigThreeObj}\newsavebox{\TabThreeCap}\newsavebox{\FigThreeCap}\newlength{\TabFigH}
\begin{table}[t]
\sbox{\TabThreeObj}{\small\setlength{\tabcolsep}{3pt}\resizebox{\ifdim\width>0.47\linewidth 0.47\linewidth\else\width\fi}{!}{\begin{tabular}{@{}clccc@{}}
\toprule
$K$ & Descriptions & 3B + 8B & 7B + 4B & 7B + 32B \\
\midrule
1 & \Sstrict & 51.0 & 52.7 & 56.3 \\
1 & \Sboth & 52.4 & 53.3 & 58.0 \\
\midrule
2 & \Sstrict{} + \Sstrict & 52.6 & 54.4 & 58.7 \\
2 & \Stype{} + \Stype & 52.1 & 54.9 & 59.6 \\
2 & \AoABoth & 52.8 & 55.2 & 60.1 \\
2 & \AoASwitch & 53.6 & 56.0 & 59.3 \\
2 & \method & 53.5 & 55.3 & 59.8 \\
\bottomrule
\end{tabular}
}}%
\sbox{\FigThreeObj}{\includegraphics[width=0.45\linewidth]{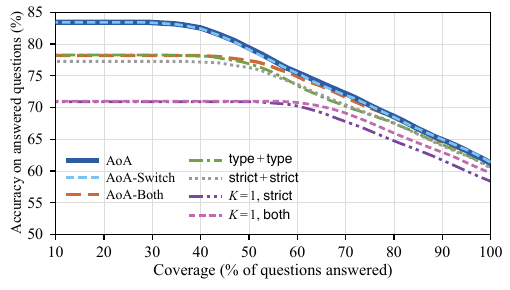}}%
\sbox{\TabThreeCap}{\begin{minipage}[b]{0.47\linewidth}\captionsetup{position=bottom,skip=0pt}%
\captionof{table}{Accuracy (\%, scoring of \cref{tab:main}; macro average over the benchmarks of each setting) by number of samples, stopping rule and descriptions. $K{=}1$: a single sample with a self-judged stop (\cref{sec:setting}); $K{=}2$: the gate of \method. \Sboth: concatenation of \Sstrict{} and \Stype; \AoABoth{} and \AoASwitch: other assignments of the descriptions (\cref{sec:aoa}). Per benchmark: \cref{tab:main} and Appendix~\cref{tab:controls}; round-1 stops and calls: Appendix~\cref{tab:ladder_full}.\label{tab:ladder}}
\end{minipage}}%
\sbox{\FigThreeCap}{\begin{minipage}[b]{0.45\linewidth}\captionsetup{position=bottom,skip=0pt}%
\captionof{figure}{Accuracy on the answered questions against coverage, when the questions are answered in order of how the loop ends (round-1 agreements first; $K{=}1$: by the round of its answer; \cref{sec:supp_ends}). Full replies, scored per question (WeMath as well), macro average over the 15 pairs of setting and benchmark with these runs. \label{fig:coverage}}
\end{minipage}}%
\setlength{\TabFigH}{\dimexpr\ht\TabThreeObj+\dp\TabThreeObj+\abovecaptionskip+\ht\TabThreeCap\relax}%
\ifdim\dimexpr\ht\FigThreeObj+\dp\FigThreeObj+\abovecaptionskip+\ht\FigThreeCap\relax>\TabFigH
  \setlength{\TabFigH}{\dimexpr\ht\FigThreeObj+\dp\FigThreeObj+\abovecaptionskip+\ht\FigThreeCap\relax}\fi
\begin{minipage}[t][\TabFigH][s]{0.47\linewidth}
\vspace{0pt}\nointerlineskip\hbox to\linewidth{\hss\box\TabThreeObj\hss}\vskip\abovecaptionskip\vfill\nointerlineskip\box\TabThreeCap
\end{minipage}\hfill
\begin{minipage}[t][\TabFigH][s]{0.45\linewidth}
\vspace{0pt}\nointerlineskip\hbox to\linewidth{\hss\box\FigThreeObj\hss}\vskip\abovecaptionskip\vfill\nointerlineskip\box\FigThreeCap
\end{minipage}
\end{table}

Throughout this section, two runs are compared with the scoring of \cref{tab:main}, over all questions of the settings that have both runs, with each question weighted equally (\cref{tab:ladder} averages over benchmarks) (paired 95\% confidence intervals: \cref{sec:supp_ladder}).

\subsection{Stopping rule}
\label{sec:abl_ladder}

\Cref{tab:ladder} varies the number of samples, the stopping rule and the descriptions under the same loop and round budget: a single sample that stops at its first answer ($K{=}1$, a self-judged stop) or two samples with the gate of \method ($K{=}2$), conditioned on \Sstrict, \Stype{} or the concatenation of both descriptions (\Sboth).
With the same descriptions and round budget, two samples with the gate of \method improve accuracy over a single self-judged sample by 2.01 points with \Sstrict{} and by 1.62 points with \Sboth{}, in the three settings of \cref{tab:ladder}. They are more accurate in 27 of the 30 per-benchmark comparisons (15 pairs of setting and benchmark, each with \Sstrict{} and with \Sboth; Appendix~\cref{tab:controls}), at about three times the number of reasoner calls.

We ablate two components of the gate in \method{} (\cref{tab:gate}; \cref{sec:supp_gate}).
Without the persistence round, the loop terminates at the first agreement after sub-answers. Accuracy then decreases in 13 of the 20 runs of \cref{tab:gate}, significantly in 4, and increases significantly in none; on average, it decreases by 0.23 points, while about one reasoner call per question is saved.
Reducing the budget from $n=3$ to $n=2$ rounds changes accuracy by $-$0.08 points on average (8 of the 20 runs above, 9 below, 1 significantly below), while saving about one reasoner call per question.
With both components removed, the loop issues 4.00 reasoner calls per question in the runs of \cref{tab:gate} and still exceeds the published result in 16 of the 17 comparisons.

\subsection{Descriptions}
\label{sec:abl_desc}

A second description raises accuracy: \method{} is 0.7 to 1.0 points more accurate than two samples that share the strict or the type-aware description and 1.4 points more accurate than two that share DRP's description, and a single self-judged sample gains 1.3 points when it reads both descriptions instead of only the strict one (\cref{sec:supp_assign}). When either description is shared by both samples, the two yield comparable accuracy, and a shared description can mislead both samples at once: in \cref{fig:qual}a, two samples that read the type-aware description agree on a wrong answer in round~1, which \method{} avoids.

The assignment of the descriptions to the samples has little effect on overall accuracy: \AoABoth{}, in which each sample reads both descriptions, and \AoASwitch{}, which reads them as \method{} in round~1 and as \AoABoth{} afterwards, are within 0.3 points of \method{} (\cref{sec:supp_assign}). It does, however, change how the loop stops. When the samples read different descriptions in round~1, as in \method{} and \AoASwitch{}, they agree in that round on fewer questions but more often correctly (Appendix~\cref{tab:ladder_full}), and their agreement is a more reliable stopping signal: if the questions are answered in order of how the loop ends, round-1 agreements first, these two are 4 to 5 points more accurate than \AoABoth{} at coverages of 20 to 40\% (\cref{fig:coverage}). In exchange, more of their questions end in the forced vote, which is correct on only about a third of them in each setting (Appendix~\cref{tab:ends}), and \AoABoth{} issues about 0.6 fewer reasoner calls per question (\cref{sec:supp_assign}).

\method{} falls furthest below \Sstrict{} + \Sstrict{} on LogicVista with 7B + 32B, by 4.7 points. The whole gap arises on the 209 questions that neither run stops in round~1: \method{} ends most of them in the forced vote and answers 30\% of them correctly, compared with 40\% (\cref{sec:supp_assign}). \Cref{fig:qual}b shows such a question: the VLM mislocates the missing cell and miscounts the symbols, the samples never agree, and the forced vote is wrong.

\section{Conclusion}
\label{sec:conclusion}

We studied when a text-only reasoner should acquire further visual evidence from a VLM and when it should commit to an answer.
\method grounds both decisions in two samples of the reasoner, each conditioned on a different question-agnostic description of the image: their agreement determines when to stop, and their requests or disagreement become queries to the VLM.
It exceeds the published results in \textbf{all 17} available comparisons across four VLM--LLM pairs and five benchmarks, by \textbf{4.4 points} on average.
Within the same loop, two samples that stop on agreement are \textbf{1.6 to 2.0 points} more accurate than a single sample that stops at its first answer, and a second description raises accuracy by \textbf{0.7 to 1.0 points} with two samples and by \textbf{1.3 points} for a single sample.
Giving each sample both descriptions instead (\AoABoth{}) is about as accurate and needs fewer calls, which suits applications that must answer every question at a lower cost; with different descriptions in round~1, as in \method{}, an agreement in that round is a more reliable stopping signal, which suits applications that may abstain on questions without an early agreement.

\paragraph{Limitations and future work.}
\leavevmode\method{} trades computation for accuracy: it requires about three times as many reasoner calls as a single-sample loop, five to six reasoner and VLM calls per question on average (\cref{sec:cost}; Appendix~\cref{tab:ladder_full}). When the samples have not agreed within three rounds, the prediction falls back to the forced vote, which decides 32 to 39\% of the questions (Appendix~\cref{tab:ends}) and is correct on only about a third of them in each setting. Resolving such persistent disagreements more reliably than by voting is a promising direction for future work.

\bibliographystyle{plainnat}
\bibliography{main}

\clearpage
\appendix
\crefalias{section}{appendix}
\crefalias{subsection}{appendix}
\section{Prompts}
\label{sec:supp_prompts}
The prompts are given verbatim.
Placeholders are in braces: \texttt{\{caption\}} is the description that the sample reads or, when it reads both, the strict description followed by ``Second description:'' and the type-aware one, \texttt{\{history\}} lists earlier sub-questions with the answers of the Perception Module (empty in round~1), \texttt{\{options\}} is empty for open questions, \texttt{\{fmt\}} is the answer format (\eg ``\textless the letter of the correct option\textgreater''), \texttt{\{candidates\}} lists the distinct answers given in the round, separated by commas, and \texttt{\{k\}}${}=m=3$.

\paragraph{Descriptions (Perception Module).}
\mbox{}\\
Strict description (\Sstrict):
{\scriptsize\begin{verbatim}
Describe the image(s) in detail: objects, attributes, positions and relations, and transcribe all text, numbers, labels,
axes and table entries exactly. Report only what is visible: do not solve, calculate or infer anything that is not drawn
or written. For diagrams, list every label, number, unit and mark (right-angle marks, equal-length ticks, parallel
marks, arcs) and say exactly which point, segment or angle each one belongs to.
\end{verbatim}}
\noindent Type-aware description (\Stype):
{\scriptsize\begin{verbatim}
Describe the image(s) for someone who cannot see them. First say what kind of image it is (for example a geometry
diagram, a chart or plot, a table, a map, a photo, a screenshot or a document). Then: for a diagram, list every point,
line and shape and every label, number, unit and mark (right-angle marks, equal-length ticks, parallel marks, arcs), and
say exactly which point, segment or angle each one belongs to; for a chart or plot, give the title, the axis labels and
tick values and the legend, and read off every data value as precisely as you can; for a table, transcribe it row by
row; for a photo or scene, describe the objects with their counts, colours, positions and relations. Transcribe all text
and numbers exactly. Report what is shown: do not solve the problem or calculate anything that is not shown.
\end{verbatim}}
\noindent With the 3B VLM, a type-aware description of \method{} has \LenseType{} words on average and a strict one \LenseStrict{}; with the 7B VLM, \LendrpType{} and \LendrpStrict{}.
DRP's descriptions have 275 words on average with the 3B VLM and 147 with the 7B VLM; its description prompt, taken verbatim from its code (\Sdrp; both samples read this description in the \Sdrp{} + \Sdrp{} control of \cref{tab:controls}):
{\scriptsize\begin{verbatim}
Please provide a detailed description of the image directly. If there are multiple images, please explain the
differences and the related aspects between them. Do not provide or infer information that is not present in the images.
\end{verbatim}}

\paragraph{Decision (Reasoning Module, each round).}
{\scriptsize\begin{verbatim}
You are answering a question about an image that you cannot see. A visual assistant can look at the image for you.
What you know so far:
Image description (written by the visual assistant, may be imprecise or incomplete):
{caption}
{history}
Question: {question}
{options}
First decide whether the information above is sufficient to answer the question with confidence.
- If it is sufficient, reply exactly in this format:
Decision: ANSWER
Final Answer: {fmt}
- If it is not sufficient, ask the visual assistant for the missing visual information. Ask at most {k} short, specific
questions about what is shown in the image (it cannot do calculations for you). Reply exactly in this format:
Decision: ASK
Question 1: ...
Question 2: ...
\end{verbatim}}
\noindent \texttt{\{history\}} starts with ``Questions you asked and the visual assistant's answers:'', followed by a ``Q:'' line and an ``A:'' line per sub-question.

\paragraph{Sub-question (Perception Module).}
The Perception Module sees the image and this text, the sub-question prompt of DRP~\cite{jia2025drp} taken verbatim from its code, but not the main question or the options:
{\scriptsize\begin{verbatim}
You are a professional visual analysis assistant. Please provide your analysis in JSON format with two parts:

1. reasoning: Detailed analysis considering:
   - Main visual elements in the image(s)
   - Spatial relationships between these elements
   - Any details that might help answer the question
   - If multiple images, describe each and their relationships
2. answer: Direct response to the question

Question: {sub-question}

Please return your response in this format:
```json
{
    "reasoning": "detailed analysis process",
    "answer": "your answer",
}
```
\end{verbatim}}
\noindent The reply is parsed as JSON and enters the history as ``Visual analysis: \textless reasoning\textgreater'' followed by ``Result: \textless answer\textgreater''.

\paragraph{Discriminating questions (Questioner).}
Same context as the decision prompt, ending with the text below.
The description block holds the descriptions in use, separated by ``Second description:'' when there are two.
{\scriptsize\begin{verbatim}
Different lines of reasoning lead to different answers: {candidates}. Ask the visual assistant at most {k} short,
specific questions about what is shown in the image whose answers would decide between these candidates (it cannot do
calculations for you). Do not mention the candidate answers or any value you expect in the questions. Reply exactly in
this format:
Question 1: ...
Question 2: ...
\end{verbatim}}

\paragraph{Forced answer (Reasoning Module, after $n$ rounds).}
{\scriptsize\begin{verbatim}
You are answering a question about an image that you cannot see. A visual assistant looked at the image for you.
Image description (may be imprecise or incomplete):
{caption}
{history}
Question: {question}
{options}
Give your best answer now, even if you are not certain. Reply in this format:
Final Answer: {fmt}
\end{verbatim}}

\section{Implementation details}
\label{sec:supp_impl}
Both models are served by vLLM~\cite{kwon2023vllm}.
The Reasoning Module runs in thinking mode with the decoding settings recommended for Qwen3~\cite{yang2025qwen3} (temperature 0.6, top-$p$ 0.95, top-$k$ 20) for decisions, discriminating questions and forced answers.
The first generation, thinking and answer together, is capped at 12,288 tokens.
If the cap is reached before the thinking is closed, we append Qwen3's early-stop text and \texttt{</think>}, and the model continues for up to 4,096 tokens~\cite{muennighoff2025s1}.
The Perception Module decodes greedily, with up to 1,024 tokens for a description or a sub-answer and, for Qwen2.5-VL, the repetition penalty of 1.05 set by default in its generation configuration (RACRO-7B-CRO sets none).
Images are downscaled to at most 1,003,520 pixels.
Scoring uses VLMEvalKit at commit 0da42cd, with gpt-4o-mini-2024-07-18 as the judge. On MMMU, the multiple-choice evaluation of VLMEvalKit (\texttt{mcq\_vanilla\_eval}) is applied to the questions and answers of the Hugging Face validation split. The runs used NVIDIA A100, H100, H200 and L40S GPUs; one run of \method{} over the five benchmarks of a setting generates 112M to 137M reasoner tokens.
Seeds are fixed per item, decision draw and sample.
Answers are compared by the keys of \cref{eq:agree}: option letters and sets of letters, numbers by value and other answers as lower-case strings without spaces.
\section{Parsed final answers}
\label{sec:supp_parsed}
\Cref{tab:main} scores the full visible reply of \method{} with VLMEvalKit as shipped, as the released code of RAPID and DRP does. The scored reply is the latest reply that gives the final answer (on an agreement, that of sample~1).
\Cref{tab:parsed} gives the score of the final answer parsed from the loop for \method{} and the two other assignments of the descriptions (\cref{sec:aoa}).

\begin{table}[h]
\centering
\small
\setlength{\tabcolsep}{3pt}
\resizebox{\ifdim\width>\linewidth\linewidth\else\width\fi}{!}{\begin{tabular}{@{}llcccccc@{}}
\toprule
Setting & Run & MathVista & MathVision & MMMU & WeMath & LogicVista & Avg \\
\midrule
3B + 8B & \AoASplit & 69.6 & 47.2 & 64.2 & 33.1 & 54.6 & 53.8 \\
 & \AoASwitch & 68.8 & 47.2 & 64.1 & 33.9 & 55.5 & 53.9 \\
 & \AoABoth & 66.8 & 47.6 & 64.1 & 32.8 & 54.8 & 53.2 \\
\midrule
RACRO + 8B & \AoASplit & 74.0 & 49.8 & 65.7 & 38.8 & 57.5 & 57.2 \\
 & \AoASwitch & 74.1 & 50.6 & 66.2 & 41.1 & 60.2 & 58.4 \\
 & \AoABoth & 72.6 & 49.7 & 65.9 & 39.5 & 56.8 & 56.9 \\
\midrule
7B + 4B & \AoASplit & 72.3 & 47.5 & 62.7 & 39.6 & 55.7 & 55.6 \\
 & \AoASwitch & 72.4 & 47.4 & 63.7 & 40.4 & 57.5 & 56.3 \\
 & \AoABoth & 73.6 & 47.2 & 62.1 & 41.1 & 54.4 & 55.7 \\
\midrule
7B + 32B & \AoASplit & 75.2 & 54.9 & 70.8 & 43.6 & 57.3 & 60.4 \\
 & \AoASwitch & 75.5 & 54.0 & 69.0 & 43.5 & 56.6 & 59.7 \\
 & \AoABoth & 76.1 & 55.9 & 69.1 & 41.6 & 59.1 & 60.4 \\
\bottomrule
\end{tabular}
}
\caption{Accuracy (\%) with the final answer parsed from the loop, of \method{} and of the two other assignments of the descriptions (\AoASwitch, \AoABoth; \cref{sec:aoa}). Avg: macro average over the benchmarks of the setting; WeMath: Score (Strict). Full visible replies: \cref{tab:main} (\method{}) and \cref{tab:controls} (\AoASwitch, \AoABoth).}
\label{tab:parsed}
\end{table}

\section{\texorpdfstring{Stopping rule and descriptions}{Stopping rule and descriptions}}
\label{sec:supp_ladder}
\Cref{tab:controls} gives the per-benchmark accuracy of the runs other than \method{} (\cref{tab:main}): the single-sample runs, the runs in which both samples read one description (\Sstrict, \Stype{} or DRP's description, \Sdrp), \AoABoth{} and \AoASwitch{}.
These runs vary the stopping rule ($K{=}1$ versus $K{=}2$ with the same descriptions; \cref{sec:supp_k1}) and the descriptions, one shared by both samples or two in \method{}, \AoASwitch{} and \AoABoth{} (\cref{sec:supp_assign}).
A run with $K{=}1$ has a single sample, which stops at its first answer, without a persistence round, or gives a forced answer after $n$ rounds. It asks at most $m=3$ sub-questions per round.
With \Sboth, a sample reads the strict description followed by the type-aware one.
A round-1 stop is a stop in the first decision draw: the sample answers ($K{=}1$) or the two samples agree ($K{=}2$).
In \cref{sec:supp_k1,sec:supp_assign}, differences are computed with the scoring of \cref{tab:main}, paired over questions and taken over all questions of the settings that have both runs, with 95\% bootstrap confidence intervals as in \cref{sec:setup}.

\Cref{tab:ladder_full} gives, for the single-sample runs, \method{}, \AoASwitch{} and \AoABoth{} and averaged over the benchmarks of each setting, the share of questions with a round-1 stop (Stop@1), the accuracy on them (Acc.@1), the calls per question, counted as in \cref{sec:cost} (reasoner calls comprise all decision draws, including persistence rounds and forced answers, and the discriminating calls; VLM calls comprise the descriptions and the sub-answers), and the share of the errors that come from round-1 stops, which no sub-question has checked:
\begin{equation}
\mathrm{Unchk.} = \frac{\#\,\text{questions answered wrongly after a round-1 stop}}{\#\,\text{questions answered wrongly}}.
\label{eq:unchk}
\end{equation}

\begin{table}[h]
\centering
\small
\setlength{\tabcolsep}{3pt}
\resizebox{\ifdim\width>\linewidth\linewidth\else\width\fi}{!}{\begin{tabular}{@{}lclcccccc@{}}
\toprule
Setting & $K$ & Descriptions & Stop@1 & Acc.@1 & Unchk. & Acc. & $\Rea$ & $\Per$ \\
\midrule
3B + 8B & 1 & \Sstrict & 56.3 & 70.1 & 38.4 & 51.0 & 1.76 & 3.21 \\
  & 1 & \Sboth & 62.6 & 69.4 & 44.9 & 52.4 & 1.67 & 3.96 \\
  & 2 & \AoABoth & 49.0 & 75.9 & 28.3 & 52.8 & 5.23 & 5.50 \\
 & 2 & \AoASwitch & 39.4 & 80.6 & 18.7 & 53.6 & 5.69 & 5.85 \\
  & 2 & \AoASplit & 39.4 & 80.6 & 18.7 & 53.5 & 5.74 & 6.04 \\
\midrule
7B + 4B & 1 & \Sstrict & 67.5 & 67.8 & 50.6 & 52.7 & 1.55 & 2.28 \\
  & 1 & \Sboth & 71.6 & 67.2 & 55.8 & 53.3 & 1.49 & 3.13 \\
  & 2 & \AoABoth & 56.2 & 75.2 & 34.3 & 55.2 & 4.82 & 4.50 \\
 & 2 & \AoASwitch & 44.5 & 82.0 & 20.4 & 56.0 & 5.47 & 4.92 \\
  & 2 & \AoASplit & 44.5 & 82.0 & 19.9 & 55.3 & 5.56 & 5.08 \\
\midrule
7B + 32B & 1 & \Sstrict & 64.4 & 74.8 & 41.4 & 56.3 & 1.63 & 2.66 \\
  & 1 & \Sboth & 67.3 & 76.3 & 43.0 & 58.0 & 1.56 & 3.53 \\
  & 2 & \AoABoth & 54.6 & 83.5 & 26.2 & 60.1 & 4.86 & 4.95 \\
 & 2 & \AoASwitch & 44.7 & 87.6 & 16.1 & 59.3 & 5.37 & 5.32 \\
  & 2 & \AoASplit & 44.7 & 87.7 & 16.2 & 59.8 & 5.46 & 5.51 \\
\bottomrule
\end{tabular}
}
\caption{Single-sample runs ($K{=}1$), \method{}, \AoASwitch{} and \AoABoth{} (\cref{sec:aoa}) per setting (macro averages over the benchmarks of the setting). Stop@1: share of questions (\%) that stop in round~1; Acc.@1: their accuracy per question; Unchk.: share of all errors (\%, per question) that are round-1 stops, \cref{eq:unchk}; Acc.: final accuracy (scoring of \cref{tab:main}); $\Rea$, $\Per$: calls per question.}
\label{tab:ladder_full}
\end{table}

\begin{table}[h]
\centering
\small
\setlength{\tabcolsep}{3pt}
\resizebox{\ifdim\width>\linewidth\linewidth\else\width\fi}{!}{%
\begin{tabular}{@{}lclcccccc@{}}
\toprule
Setting & $K$ & Descriptions & MathVista & MathVision & MMMU & WeMath & LogicVista & Avg \\
\midrule
3B + 8B & 1 & \Sstrict & 66.9 & 44.5 & 62.0 & 29.1 & 52.6 & 51.0 \\
  & 1 & \Sboth & 67.6 & 45.8 & 63.3 & 30.6 & 54.8 & 52.4 \\
 & 2 & \Sstrict{} + \Sstrict & 67.3 & 45.8 & 63.9 & 32.1 & 53.9 & 52.6 \\
 & 2 & \Stype{} + \Stype & 67.0 & 45.0 & 64.2 & 31.5 & 52.6 & 52.1 \\
 & 2 & \Sdrp{} + \Sdrp & 64.4 & 46.3 & 61.7 & 32.9 & 52.1 & 51.5 \\
& 2 & \AoABoth & 66.9 & 46.6 & 63.9 & 32.8 & 53.9 & 52.8 \\
& 2 & \AoASwitch & 68.8 & 46.2 & 63.9 & 33.9 & 55.3 & 53.6 \\
 \midrule
RACRO + 8B & 2 & \AoABoth & 72.5 & 48.9 & 65.8 & 39.5 & 56.2 & 56.6 \\
& 2 & \AoASwitch & 74.1 & 49.6 & 66.1 & 41.1 & 59.3 & 58.0 \\
 \midrule
7B + 4B & 1 & \Sstrict & 69.9 & 45.1 & 59.4 & 36.8 & 52.1 & 52.7 \\
  & 1 & \Sboth & 71.1 & 44.7 & 60.1 & 38.0 & 52.6 & 53.3 \\
 & 2 & \Sstrict{} + \Sstrict & 71.7 & 46.6 & 61.8 & 38.7 & 53.5 & 54.4 \\
 & 2 & \Stype{} + \Stype & 72.7 & 47.5 & 61.6 & 38.6 & 54.1 & 54.9 \\
 & 2 & \Sdrp{} + \Sdrp & 69.4 & 46.1 & 61.0 & 37.9 & 54.8 & 53.8 \\
& 2 & \AoABoth & 73.5 & 46.2 & 61.6 & 41.1 & 53.7 & 55.2 \\
& 2 & \AoASwitch & 72.4 & 46.4 & 63.4 & 40.4 & 57.3 & 56.0 \\
 \midrule
7B + 32B & 1 & \Sstrict & 72.5 & 49.0 & 67.1 & 38.0 & 55.0 & 56.3 \\
  & 1 & \Sboth & 74.2 & 51.4 & 68.3 & 40.1 & 55.9 & 58.0 \\
 & 2 & \Sstrict{} + \Sstrict & 74.1 & 52.0 & 66.8 & 39.0 & 61.7 & 58.7 \\
 & 2 & \Stype{} + \Stype & 75.8 & 53.2 & 69.2 & 39.6 & 60.2 & 59.6 \\
 & 2 & \Sdrp{} + \Sdrp & 72.4 & 53.1 & 67.7 & 41.4 & 56.2 & 58.2 \\
& 2 & \AoABoth & 76.1 & 55.0 & 68.6 & 41.6 & 59.1 & 60.1 \\
& 2 & \AoASwitch & 75.5 & 53.0 & 68.2 & 43.5 & 56.2 & 59.3 \\
\bottomrule
\end{tabular}}
\caption{Accuracy (\%, scoring of \cref{tab:main}) per benchmark of the runs other than \method{} (\cref{tab:main}); Avg: macro average over the benchmarks of the setting; WeMath: Score (Strict). $K{=}1$: a single sample that stops at its first answer; $K{=}2$: two samples with the gate of \method; \Sdrp: DRP's description prompt.}
\label{tab:controls}
\end{table}

\subsection{Single sample with a self-judged stop}
\label{sec:supp_k1}
Both runs condition on \Sstrict{} under the same round budget: a single sample that stops at its first answer, or two samples that stop on agreement under the gate of \method.
Two samples with the gate improve accuracy over the single sample by +2.0 [+1.5, +2.5] points, at about three times the number of reasoner calls per question (\cref{tab:ladder_full}).
The gain is +1.8, +1.6 and +2.6 points with 3B + 8B, 7B + 4B and 7B + 32B, respectively, and its interval excludes zero in each case.
The single sample is more accurate only on MMMU with 7B + 32B (67.1 versus 66.8\%). With \Sboth{} in both runs, that is, a single sample versus \AoABoth{}, the gain is +1.6 [+1.1, +2.1] points, and the single sample is more accurate in 2 of the 15 per-benchmark comparisons.

\subsection{\texorpdfstring{Ablations of the gate}{Ablations of the gate}}
\label{sec:supp_gate}
The ablations of \cref{tab:gate,tab:gate_runs} remove the persistence round of \AoASplit{}, reduce its round budget from $n=3$ to $n=2$, or both. Each ablation uses the same seeds as \AoASplit{} and therefore makes the same decision draws until it stops where \AoASplit{} would continue.
\textbf{Without the persistence round.} The loop stops at the first agreement after sub-answers and returns the agreed answer of sample~1.
\textbf{At most two rounds.} After the second round of VLM queries, both samples give their forced answers without a further decision draw, as in \cref{alg:aoa} with $n=2$, and the loop returns the vote of \cref{eq:vote} over the answers given before that point and these two forced answers.
\textbf{Both.} The first rule applies if its agreement comes before the third round, and the second applies otherwise.
\textbf{Calls} count the decision draws up to the stopping point, the discriminating calls and, when an ablation ends in a vote, the two forced answers.
\textbf{Scoring.} Each ablation is scored as \method{} in \cref{tab:main}, on the full visible reply (\cref{sec:setup}). Differences from \AoASplit are paired over questions (WeMath: over problems) with 95\% bootstrap confidence intervals. \Cref{tab:gate} summarizes them over the 20 runs of the four settings, and \cref{tab:gate_runs} lists them. Over all questions of the four settings, removing the persistence round changes accuracy by $-$0.24 [$-$0.35, $-$0.12] points and stopping after two rounds by +0.02 [$-$0.25, +0.29].

\begin{table*}[t]
\centering
\small
\setlength{\tabcolsep}{3pt}
\resizebox{\ifdim\width>\linewidth\linewidth\else\width\fi}{!}{\begin{tabular}{@{}llcccc@{}}
\toprule
Setting & Benchmark & \AoASplit & $n=3$, no pers. & $n=2$ & $n=2$, no pers. \\
\midrule
3B + 8B & MathVista & 69.7 & +0.00 [$-$0.60, +0.50] & $-$0.80 [$-$2.00, +0.30] & $-$0.80 [$-$2.00, +0.40] \\
 & MathVision & 46.3 & $-$0.30 [$-$0.66, +0.03] & $-$0.39 [$-$1.22, +0.46] & $-$0.46 [$-$1.32, +0.43] \\
 & MMMU & 64.0 & $-$0.22 [$-$0.78, +0.22] & +1.00 [$-$0.67, +2.67] & +1.00 [$-$0.67, +2.67] \\
 & WeMath & 33.1 & \textbf{$-$0.67 [$-$1.24, $-$0.19]} & +0.57 [$-$1.05, +2.19] & +0.48 [$-$1.14, +2.10] \\
 & LogicVista & 54.1 & +0.00 [$-$0.67, +0.67] & $-$0.22 [$-$2.24, +1.79] & +0.00 [$-$2.01, +2.01] \\
\midrule
RACRO + 8B & MathVista & 73.9 & $-$0.40 [$-$1.00, +0.10] & +0.30 [$-$0.70, +1.30] & +0.20 [$-$0.80, +1.20] \\
 & MathVision & 48.8 & $-$0.30 [$-$0.66, +0.07] & $-$0.07 [$-$0.89, +0.72] & $-$0.03 [$-$0.82, +0.82] \\
 & MMMU & 65.7 & +0.11 [$-$0.33, +0.67] & +0.33 [$-$1.22, +2.00] & +0.11 [$-$1.44, +1.67] \\
 & WeMath & 38.8 & $-$0.19 [$-$1.14, +0.76] & +1.71 [$-$0.10, +3.71] & +1.24 [$-$0.57, +3.14] \\
 & LogicVista & 56.6 & +0.00 [$-$0.67, +0.67] & +0.00 [$-$1.79, +1.79] & +0.22 [$-$1.57, +2.01] \\
\midrule
7B + 4B & MathVista & 72.3 & \textbf{$-$0.40 [$-$0.80, $-$0.10]} & +0.00 [$-$0.80, +0.90] & $-$0.20 [$-$1.10, +0.70] \\
 & MathVision & 46.5 & +0.00 [$-$0.43, +0.43] & +0.53 [$-$0.33, +1.41] & +0.33 [$-$0.53, +1.22] \\
 & MMMU & 62.3 & $-$0.44 [$-$1.00, +0.11] & $-$0.89 [$-$2.33, +0.56] & $-$1.00 [$-$2.44, +0.45] \\
 & WeMath & 39.6 & +0.19 [$-$0.48, +0.86] & +0.57 [$-$0.86, +2.00] & +0.38 [$-$1.14, +1.90] \\
 & LogicVista & 55.5 & \textbf{$-$0.89 [$-$1.79, $-$0.22]} & $-$0.67 [$-$2.46, +1.12] & $-$1.12 [$-$2.91, +0.67] \\
\midrule
7B + 32B & MathVista & 75.0 & $-$0.10 [$-$0.90, +0.60] & +0.00 [$-$1.00, +1.00] & $-$0.10 [$-$1.10, +0.90] \\
 & MathVision & 53.9 & $-$0.03 [$-$0.39, +0.33] & +0.30 [$-$0.59, +1.22] & +0.23 [$-$0.69, +1.15] \\
 & MMMU & 69.7 & \textbf{$-$0.89 [$-$1.67, $-$0.11]} & $-$0.67 [$-$2.22, +0.78] & $-$1.11 [$-$2.67, +0.33] \\
 & WeMath & 43.6 & $-$0.38 [$-$1.05, +0.10] & \textbf{$-$2.29 [$-$4.19, $-$0.38]} & \textbf{$-$2.19 [$-$4.10, $-$0.38]} \\
 & LogicVista & 57.0 & +0.22 [$-$0.67, +1.12] & $-$0.89 [$-$3.36, +1.57] & $-$1.12 [$-$3.58, +1.34] \\
\bottomrule
\end{tabular}
}
\caption{Ablations of the gate per run (scoring of \cref{tab:main}): accuracy of \AoASplit (\%) and paired change of each ablation in points, with 95\% interval. Bold: the interval excludes zero.}
\label{tab:gate_runs}
\end{table*}

\subsection{How the runs end}
\label{sec:supp_ends}
\Cref{tab:ends} combines the benchmarks of each setting, with each question weighted equally (WeMath counted per question).
For each question, the loop ends on an agreement in round~1, on an agreement confirmed after sub-answers (persistence round), or in the forced vote after $n$ rounds.
For \cref{fig:coverage}, we answer the questions of each run in order of how the loop ends and abstain on the rest. Questions that end on an agreement in round~1 come first, followed by those with an agreement confirmed after sub-answers and then those that end in the forced vote; within each group, questions are ordered by the share of all answers given for the question that agree with the returned answer (ties broken at random). With $K{=}1$, questions are ordered by the round in which the single sample answers.

\begin{table}[h]
\centering
\small
\setlength{\tabcolsep}{3pt}
\resizebox{\ifdim\width>\linewidth\linewidth\else\width\fi}{!}{\begin{tabular}{@{}llcccccc@{}}
\toprule
 & & \multicolumn{2}{c}{Round-1 agreement} & \multicolumn{2}{c}{Confirmed after sub-answers} & \multicolumn{2}{c}{Forced vote} \\
\cmidrule(lr){3-4}\cmidrule(lr){5-6}\cmidrule(l){7-8}
Setting & Run & Share & Acc. & Share & Acc. & Share & Acc. \\
\midrule
3B + 8B & \AoASplit & 36.2 & 79.4 & 24.9 & 56.5 & 38.9 & 32.7 \\
 & \AoASwitch & 36.2 & 79.4 & 29.0 & 54.0 & 34.8 & 32.2 \\
 & \AoABoth & 46.1 & 74.6 & 20.4 & 50.7 & 33.4 & 31.4 \\
\midrule
RACRO + 8B & \AoASplit & 42.3 & 82.8 & 25.7 & 50.5 & 32.0 & 33.7 \\
 & \AoASwitch & 42.3 & 82.7 & 27.6 & 52.3 & 30.1 & 34.3 \\
 & \AoABoth & 50.6 & 77.7 & 21.1 & 49.5 & 28.3 & 32.1 \\
\midrule
7B + 4B & \AoASplit & 42.1 & 81.2 & 25.1 & 50.5 & 32.7 & 31.3 \\
 & \AoASwitch & 42.1 & 81.3 & 28.6 & 48.1 & 29.2 & 32.6 \\
 & \AoABoth & 53.6 & 74.3 & 19.3 & 46.8 & 27.1 & 29.9 \\
\midrule
7B + 32B & \AoASplit & 42.8 & 86.2 & 22.7 & 58.4 & 34.4 & 35.3 \\
 & \AoASwitch & 42.8 & 86.2 & 26.6 & 55.4 & 30.6 & 33.3 \\
 & \AoABoth & 52.6 & 82.2 & 18.5 & 51.9 & 28.9 & 34.0 \\
\bottomrule
\end{tabular}
}
\caption{How the runs of \method{}, \AoASwitch{} and \AoABoth{} (\cref{sec:aoa}) end on all questions of the benchmarks of each setting: share of questions and accuracy on them (\%, scoring of \cref{tab:main}, per question).}
\label{tab:ends}
\end{table}

\subsection{\texorpdfstring{Descriptions}{Descriptions}}
\label{sec:supp_assign}
\textbf{Single-description runs.} \method{} is more accurate than \Sstrict{} + \Sstrict{} by +0.97 [+0.44, +1.47] points, than \Stype{} + \Stype{} by +0.72 [+0.20, +1.23] and than \Sdrp{} + \Sdrp{} by +1.36 [+0.83, +1.89]. The gains of \AoASwitch{} are identical and those of \AoABoth{} are 0.04 points smaller, with intervals above zero as well. A single self-judged sample that reads both descriptions is +1.32 [+0.76, +1.88] points more accurate than one that reads \Sstrict{}, whereas \Sstrict{} + \Sstrict{} and \Stype{} + \Stype{} are on par ($-$0.25 [$-$0.81, +0.31]).

\textbf{DRP's prompts.} The run \Sdrp{} + \Sdrp{} uses the VLM prompts of DRP (\cref{sec:supp_prompts}). It exceeds DRP's published results in five of the six comparisons (+1.2 to +6.5 points) and is on par in the sixth (LogicVista with 7B + 32B, $-$0.4; \cref{tab:main,tab:controls}).

\textbf{Assignment of the descriptions.} \method{}, \AoASwitch{} and \AoABoth{} differ only in the descriptions that each sample reads (\cref{sec:aoa}), and \AoASwitch{} makes the same round-1 draws as \method{}. \AoASwitch{} $-$ \method{} is +0.25 [$-$0.08, +0.57] points and \AoABoth{} $-$ \method{} is $-$0.01 [$-$0.45, +0.41]. Per setting, an interval excludes zero only with RACRO + 8B, where \AoASwitch{} is above \method{} and \AoABoth{} by +0.98 [+0.31, +1.64] and +0.93 [+0.10, +1.78] points. \AoABoth{}, which stops in round~1 more often, issues the fewest calls: 4.96 reasoner and 5.02 VLM calls per question on average over the four settings, compared with 5.55 and 5.56 for \method{} and 5.48 and 5.39 for \AoASwitch{}.

\textbf{First-round agreement.} With different descriptions in round~1 (\method{}, \AoASwitch{}), the samples agree in round~1 on fewer questions than when both read the same description (42.9\% versus 51.2\%) but more often correctly (83.4\% versus 77.2\%; means over the three settings of \cref{tab:ladder} and, for a shared description, over \Sstrict{} + \Sstrict, \Stype{} + \Stype{} and \Sdrp{} + \Sdrp). On the questions that both samples answer in round~1, the correctness of the two samples has a correlation of $\phi=\DiagPhiCross$ with different descriptions and \DiagPhiSame{} when they share \Sstrict{} or \Stype{} (3B + 8B; \DiagItems{} option-letter questions, exact match).

\textbf{Coverage.} Compared with \AoABoth{} as well, the samples of \method{} and \AoASwitch{} agree in round~1 on fewer questions but more often correctly in each of the four settings, and more of their questions end in the forced vote (\cref{tab:ends}). Their agreement is a more reliable stopping signal: the area under the coverage curve (\cref{fig:coverage}) is 76.5 for \method{} and 76.4 for \AoASwitch{}, compared with 73.9 for \AoABoth{} (+2.6 [+2.0, +3.2] points for \method{}), and at coverages of 20 to 40\%, the two are 4.4 to 5.2 and 4.3 to 5.2 points more accurate than \AoABoth{}, with intervals above zero. The areas of all three exceed those of the single self-judged sample with \Sstrict{} (68.3) and with \Sboth{} (68.9) by 5.6 to 8.2 and 5.0 to 7.6 points, with intervals above zero.

\textbf{LogicVista with 7B + 32B.} The samples of \method{} agree in round~1 on 39.8\% of the questions, compared with 49.9\% with \Sstrict{} + \Sstrict{}. On the 209 questions that neither run stops in round~1, \method{} is correct on 30.1\% and \Sstrict{} + \Sstrict{} on 40.2\%, a difference of 21 questions, the whole gap; \method{} ends 74\% of them in the forced vote, compared with 63\%. On the 60 questions that only \method{} leaves open, it is correct on 51.7\%, compared with 50.0\%.

\end{document}